\documentclass[10pt,twocolumn,letterpaper]{article}

\usepackage[
  left=0.8125in,
  right=0.8125in,
  top=1in,
  bottom=1.125in,
  columnsep=0.3125in,
  headheight=0pt,
  headsep=0pt
]{geometry}
\usepackage{times}

\usepackage{amsmath,amssymb,mathtools,amsthm}

\usepackage{graphicx,booktabs}
\usepackage[dvipsnames]{xcolor}
\usepackage{array,colortbl,longtable}
\usepackage[
  format=plain,
  labelformat=simple,
  labelsep=period,
  font=small,
  compatibility=false
]{caption}
\usepackage[
  font=footnotesize,
  skip=3pt,
  subrefformat=parens
]{subcaption}
\usepackage{wrapfig}

\usepackage{algorithm,algorithmic}
\usepackage{needspace,titletoc}
\usepackage{xspace,etoolbox}
\usepackage[shortlabels,inline]{enumitem}
\setlist[itemize]{noitemsep,leftmargin=*,topsep=0em}
\setlist[enumerate]{noitemsep,leftmargin=*,topsep=0em}

\usepackage[numbers,sort&compress]{natbib}
\usepackage[hyphens]{url}
\theoremstyle{plain}
\newtheorem{theorem}{Theorem}
\newtheorem{corollary}[theorem]{Corollary}
\newtheorem{proposition}[theorem]{Proposition}
\newtheorem{lemma}[theorem]{Lemma}
\theoremstyle{definition}
\newtheorem{definition}[theorem]{Definition}
\newtheorem{assumption}[theorem]{Assumption}

\newtheorem{remark}[theorem]{Remark}
\theoremstyle{plain}

\newcommand{\proofptr}[1]{%
  \par\vspace{-0.5\baselineskip}\noindent
  \emph{Proof.} See Appendix}
\newcommand{\statefield}{\mathbb{R}}
\newcommand{\safeset}{\mathcal{C}}
\newcommand{\Simage}{\mathcal{S}_{\epsilon}}
\newcommand{\policy}{\pi_{\theta}}
\newcommand{\transpose}{^{\mathsf{T}}}
\newcommand{\E}{\mathbb{E}}
\newcommand{\U}{\mathcal{U}}
\newcommand{\X}{\mathcal{X}}

\newcommand{\obs}{Z}
\newcommand{\Gcal}{\mathcal{G}}
\newcommand{\Fbar}{\bar{F}}
\DeclareMathOperator{\sign}{sign}
\DeclareMathOperator{\proj}{proj}
\DeclareMathOperator*{\argmin}{arg\,min}

\DeclareMathOperator{\tr}{tr}

\makeatletter
\patchcmd{\@maketitle}
  {\null}
  {\null\vspace{-15pt}}
  {}{}
\DeclareRobustCommand\onedot{\futurelet\@let@token\@onedot}
\def\@onedot{\ifx\@let@token.\else.\null\fi\xspace}

\makeatother

\definecolor{linkblue}{rgb}{0.21,0.49,0.74}
\usepackage[
  breaklinks,
  colorlinks,
  allcolors=linkblue
]{hyperref}
\usepackage[capitalize]{cleveref}
\crefname{section}{Sec.}{Secs.}
\Crefname{section}{Section}{Sections}
\crefname{table}{Tab.}{Tabs.}
\Crefname{table}{Table}{Tables}

\makeatletter

\renewcommand{\section}{\@startsection
  {section}{1}{\z@}
  {-8pt plus -2pt minus -1pt}
  {4pt plus 1pt minus 1pt}
  {\normalfont\fontsize{12}{14}\selectfont\bfseries}}

\renewcommand{\subsection}{\@startsection
  {subsection}{2}{\z@}
  {-6pt plus -1pt minus -1pt}
  {3pt plus 1pt minus 1pt}
  {\normalfont\fontsize{11}{13}\selectfont\bfseries}}

\renewcommand{\subsubsection}{\@startsection
  {subsubsection}{3}{\z@}
  {-5pt plus -1pt minus -1pt}
  {2pt plus 1pt minus 1pt}
  {\normalfont\fontsize{10}{12}\selectfont\bfseries}}

\renewenvironment{abstract}{%
  \par
  {\centering\normalfont\fontsize{11}{13}\selectfont
   \bfseries\abstractname\par}
  \vspace{4pt}
  \normalfont\normalsize\itshape
  \noindent\ignorespaces
}{%
  \par\vspace{6pt}
  \ignorespacesafterend
}
\makeatother

\title{When Safety Certificates Become Attack Guides:
Visual Attacks on Perception-Based Controllers}

\author{
  Shuqi Wang\thanks{
    denotes equal contribution.
  },\enspace
  Zhuoting Cai\textsuperscript{*},\enspace
  Yu Chen,\enspace Ruijia Liu,\enspace Yue Gao,\enspace
  Xiaolin Huang,\enspace Xiang Yin\\[4pt]
  Shanghai Jiao Tong University
}

\date{}

\begin{document}
\maketitle

\begin{abstract}
Perception-based control enables autonomous systems to operate in complex environments by mapping visual observations directly to control actions. However, ensuring safety in such end-to-end policies remains challenging. In recent years, control barrier functions (CBFs) have become a widely used approach to safety-critical control. Using the system dynamics, CBFs turn the requirement of staying in a safe set into a constraint on control actions. We identify a vulnerability in perception-based controllers distilled from CBF experts: the same CBF used to certify safety can also guide adversarial attacks by revealing how control actions affect the safety margin. We propose the Safety Barrier Attack (SBA), which perturbs input images within a bounded pixel budget to induce control actions that violate the CBF condition.
We consider the white-box and black-box attack settings based on the attacker's access to the controller and measurements.
We further derive a two-sided bound on the attack gap to a per-state analytic oracle in terms of information, prediction, and optimization costs.
Experiments on autonomous racing and robotic obstacle avoidance show that SBA induces safety violations through imperceptible image perturbations, with attack effectiveness increasing as the attacker gains more information. Code will be released upon acceptance.
% In the white-box setting, SBA learns the safety-relevant action direction of the CBF residual and backpropagates it through the known controller.
% In the black-box setting, we directly optimize an offline-trained CBF residual predictor without accessing the controller. 
% We further derive a two-sided bound on the attack gap to a per-state analytic oracle, separating information, prediction, and optimization costs. 
% We also validate SBA on a physical robotic manipulator.
\end{abstract}

\section{Introduction}
\label{sec:introduction}
Safety is a fundamental requirement for autonomous systems operating in physical environments. For example, autonomous vehicles must stay within lane boundaries, while robotic systems must respect physical constraints and maintain safe distances from humans and surrounding objects. With recent advances in deep learning, \emph{perception-based control} has become an increasingly popular paradigm for autonomous systems. By directly mapping visual observations to control actions, it bypasses hand-engineered perception pipelines and enables end-to-end control in complex environments. This paradigm has been widely adopted in autonomous driving~\citep{bojarski2016end,prakash2021transfuser,hu2023uniad} and robotic manipulation~\citep{chi2023diffusion,brohan2023rt2}.

\begin{figure}[t]
  \centering
  \includegraphics[width=0.7\columnwidth]{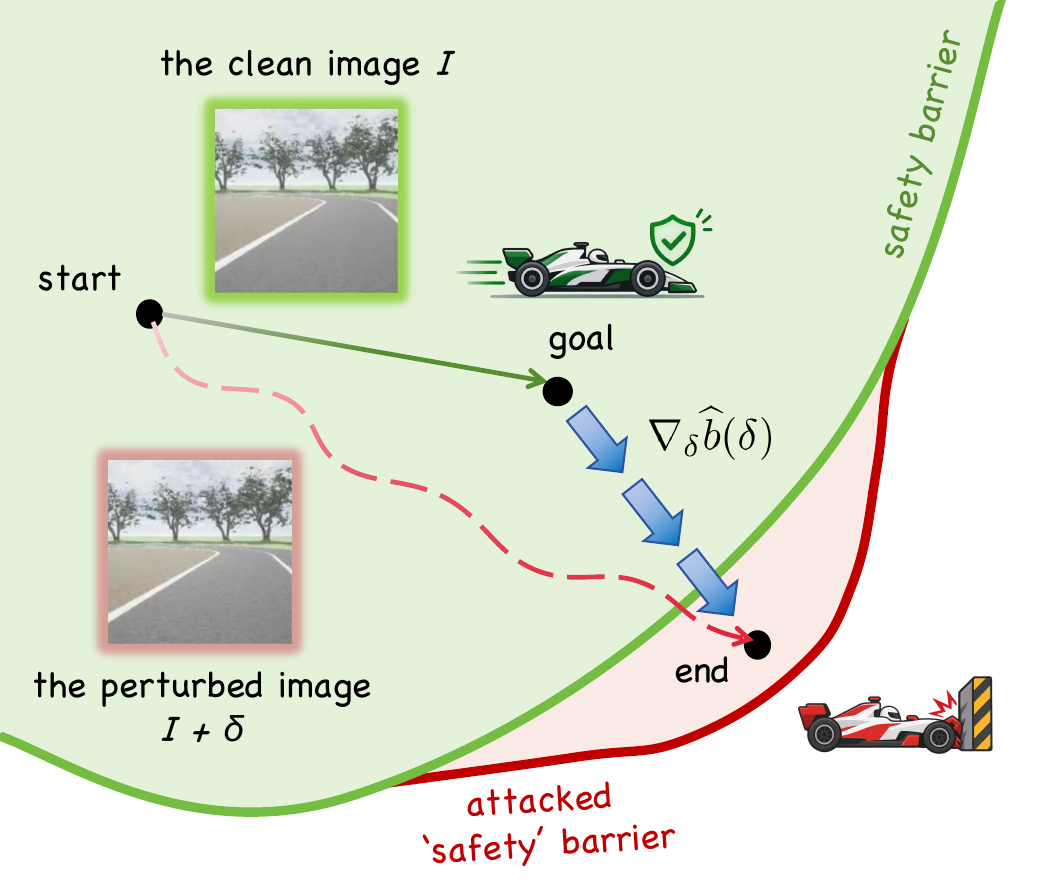}
  % \caption{Motivation of SBA. The perturbed image yields an action that satisfies a fake safety barrier but violates the true one.}
    \caption{Motivation of SBA. The perturbed image yields an action that satisfies a fake safety barrier but violates the true one.}
  \label{fig:motivation}
  \vspace{-15pt}
\end{figure}

Despite their advantages, controllers learned directly from data do not inherently provide formal safety guarantees. This has motivated research on incorporating safety mechanisms into learning-based control. Among approaches, control barrier functions (CBFs) have become a widely adopted framework for safety-critical control~\citep{ames2019control}. By leveraging system dynamics, CBFs characterize safe sets and constrain control actions to maintain their forward invariance. Recent work has extended this framework to perception-based control, including learning neural safety certificates and distilling CBF-based safe experts into end-to-end controllers~\citep{dean2021measurement,dawson2022safe,cosner2022end}. These approaches aim to transfer formal safety properties to learned perception-based policies. However, a question remains: \emph{are such controllers robust to adversarial visual perturbations?}

In this work, we identify a vulnerability in CBF-distilled controllers. Our key observation is that the CBF residual, besides certifying safety, reveals how control actions affect the safety margin. 
% For control-affine systems, the residual is affine in the control input, and its action coefficient $L_gh(x)$ characterizes the sensitivity of the safety condition to control actions. 
By exploiting this structure and the sensitivity of neural controllers to image inputs, an attacker can identify visual perturbations that drive the controller toward unsafe actions. Thus, the same safety certificate designed to protect the system can also guide attacks against it (Fig.~\ref{fig:motivation}).

Motivated by this observation, we propose the \emph{Safety Barrier Attack (SBA)}, which perturbs input images within a bounded pixel budget to induce control actions that violate the CBF condition at the true system state. We consider two attack settings based on the attacker's access to the controller and measurements. In the white-box setting, SBA learns the safety-relevant action direction of the CBF residual and backpropagates it through the known controller to the image. In the black-box setting, SBA directly optimizes an offline-trained CBF residual predictor without accessing the controller at deployment. 
A natural question is how close a practical attacker, acting only on its own observation rather than the true system state, can come to the most damaging perturbation. To answer this, we introduce an oracle that exploits the true system state to compute the optimal image perturbation, serving as a full-information benchmark. 
Comparing attacks against this oracle reveals that their suboptimality is not merely induced by imperfect training or optimization, but is fundamentally tied to what the attacker can observe. 
We conduct experiments on autonomous racing and robotic obstacle avoidance to evaluate the effectiveness of SBA and validate these findings.
% To evaluate how closely practical attacks approach the ideal, we introduce a per-state analytic oracle that uses the true system state to identify the optimal image perturbation. We show that the expected gap to this oracle is bounded below by an information cost determined solely by the attacker's observation, and above by this cost plus prediction and optimization errors. We conduct experiments on autonomous racing and robotic obstacle avoidance to evaluate the effectiveness of SBA and validate our findings. 
% We present a real-world case study on a robotic manipulator to demonstrate the proposed attack.

Our contributions are summarized as follows:
\begin{itemize}
\item \textbf{A barrier-guided visual attack.}
We introduce SBA, which exploits the structure of CBF residuals to generate image perturbations that induce unsafe control actions, and instantiate it as white-box and black-box attacks to accommodate different information access.

\item \textbf{Information-limited attack bounds.}
We show that the gap between any attack and the full-information oracle is governed by the attacker's information, prediction error, and optimization error, and that its lower bound is set by information alone and cannot be removed by better training or optimization.

\item \textbf{Experimental validation.}
We validate SBA in autonomous racing, robotic obstacle avoidance, and physical robot experiments, and confirm that attackers with more information induce more safety violations.
\end{itemize}

\section{Related Work}
\label{sec:related}

\textbf{Perception-Based Control and Adversarial Attacks.}
End-to-end policies map visual observations directly to control actions in autonomous driving and robotic manipulation~\citep{codevilla2018end,kim2024openvla}. Their reliance on visual inputs also exposes them to adversarial manipulation. Existing attacks primarily target the perception and scene understanding of these controllers by manipulating visual cues, such as road markings, lane boundaries, and lead-vehicle appearances, to induce unsafe decisions~\citep{zhou2020deepbillboard,boloor2020attacking,jing2021toogood,sato2021dirtyroad}. Similar approaches exploit visual occlusions and limited camera coverage to mislead robotic motion planners~\citep{wu2024blindspot}. While these attacks demonstrate the impact of visual manipulation on control behavior, they do not explicitly account for system dynamics or exploit formal safety constraints to identify and induce unsafe control actions. 

\textbf{Control Barrier Functions and Safe Imitation Learning.}
CBFs provide a systematic way to enforce safety by ensuring forward invariance of a prescribed safe set~\citep{ames2019control}. For control-affine systems, the CBF condition is affine in the control input and can be enforced by a quadratic program~\citep{ames2017quadratic}. Measurement-robust CBFs account for uncertainty in learned perception~\citep{dean2021measurement}. Recent work learns certificates for perception-based control or combines CBFs with visual scene representations~\citep{dawson2022locus,tong2023nerfcbf}; neural Lyapunov-barrier certificates have also been studied~\citep{dawson2022safe}. Closest to our setting, \citep{cosner2022end} studies imitation of CBF-based experts by end-to-end controllers. These works focus on constructing or certifying safe controllers, whereas we examine their vulnerability to adversarial images.

\textbf{Attacks on CBF-Based Safety Mechanisms.}
Attacks on CBF-based safety mechanisms have mainly targeted explicit online safety filters. For example, ~\citep{arnstrom2025datadriven} study stealthy and data-driven attacks that manipulate state estimates to deactivate such filters. Other work considers maintaining safety under severe sensor attacks and secure safety filtering~\citep{tan2024safety,tan2025secure}. In contrast, SBA perturbs only the image input of a CBF-distilled policy and uses learned residual models to guide unsafe actions, without requiring a runtime safety filter or separate state observer.

\section{Preliminaries}
\label{sec:prelim}

\paragraph{Notation.}
$\|\cdot\|$ and $\|\cdot\|_\infty$ denote the Euclidean and infinity norms, respectively; $v\transpose$ denotes transpose, while $\tr$, $\nabla$, $\proj_{\mathcal A}$, and $\sign$ denote trace, gradient, Euclidean projection onto $\mathcal A$, and entrywise sign, respectively.
Uppercase and lowercase letters denote random variables and their realizations, respectively, and $s=\varnothing$ indicates that no measurement is available.
$\E$ and $\Pr$ denote expectation and probability. For an observation $Z$, $\sigma(Z)$ denotes the information it provides, and $\mathcal G$-measurability means measurability with respect to $\mathcal G$.
We write $\E[Y\mid Z]=\E[Y\mid\sigma(Z)]$.
All equalities between random variables hold almost surely (a.s.).

\subsection{Perception-Based Safe Control}
\label{sec:perception-control}
Consider the control-affine, deterministic dynamics (a good assumption when dealing with robotic systems)
\begin{equation}
 \dot x=f(x)+g(x)u,\qquad x\in\statefield^n,\quad u\in\U\subset\statefield^m,
 \label{eq:dynamics}
\end{equation}
with locally Lipschitz $f,g$ and a compact action set $\U$.
Safety is encoded by a barrier function $h:\statefield^n\to\statefield$ whose zero-superlevel set $\safeset=\{x:h(x)\ge0\}$ is the safe set.
For a locally Lipschitz extended class-$\mathcal K_\infty$ function $\alpha$, the \emph{CBF residual}
\begin{equation}
 \beta(x,u)=L_fh(x)+L_gh(x)\,u+\alpha\bigl(h(x)\bigr),
 \label{eq:cbf-residual}
\end{equation}
where $L_fh=\nabla h\transpose f$ and $L_gh=\nabla h\transpose g$ are Lie derivatives, measures how strongly the action $u$ enforces the barrier.
The function $\alpha$ sets how strongly the barrier function ``pushes'' the state inward as it approaches the boundary of $\safeset$.
The condition $\beta(x,u)\ge0$ guarantees $\dot h\ge-\alpha(h)$ and hence forward invariance of $\safeset$~\citep{ames2019control}.
A state-feedback controller is \emph{safe} when $\beta(x,u)\ge0$ along its trajectories.

In perception-based control, the true state is not measured directly.
Instead a neural network $\policy$ with parameters $\theta$ acts on an onboard image $I=\mathcal R(x)\in[0,1]^d$ with $d$ pixel intensities, produced by a rendering map $\mathcal R$, together with a partial measurement $s=\mathcal P(x)$ given by a measurement map $\mathcal P$,
\begin{equation}
 u_t=\policy(I_t,s_t),\qquad I_t=\mathcal R(x_t),\quad s_t=\mathcal P(x_t).
 \label{eq:visual-policy}
\end{equation}
Safety of the deployed system is then certified through the residual evaluated along the perception-based action, $\beta\bigl(x,\policy(\mathcal R(x),\mathcal P(x))\bigr)\ge0$.
% Replacing the state by $(I,s)$ moves the safety certificate onto the perception channel.
% Whenever $\mathcal P$ is partial, the image carries safety-relevant information, and perturbing it can change the enforced action~\citep{dean2021measurement}.
% This visual dependence is the surface our attack exploits.

\subsection{CBF-Trained End-to-End Controllers with Safety Guarantee}
\label{sec:learned-cbf}
The controller $\policy$ is obtained by imitating a full-state CBF expert.
The expert solves, at each state, the pointwise-safe program
\begin{equation}
 u^\star(x)=\argmin_{u\in\U}\tfrac12\|u-u_{\mathrm{nom}}(x)\|^2
 \quad\text{s.t.}\quad \beta(x,u)\ge0,
 \label{eq:cbf-qp}
\end{equation}
where $u_{\mathrm{nom}}$ is a nominal task controller, and the student network $\policy$ is trained to reproduce $u^\star$ from the perception input $(I,s)$~\citep{cosner2022end}.
Under suitable conditions, the student controller inherits a safety guarantee from the expert 
(see Appendix).
% (see Appendix).

To set up the analysis that follows, we record that the residual in Eq.~\eqref{eq:cbf-residual} is \emph{affine in the action},
\begin{equation}
 \beta(x,u)=c(x)+a(x)\,u,\quad
 c=L_fh+\alpha\circ h,\quad a=L_gh,
 \label{eq:residual-affinity}
\end{equation}
where $a(x)\in\statefield^{1\times m}$ is the \emph{safety-relevant action direction}, which describes how a change in control reshapes the safety margin.
A full-state safe feedback $k(x)$ with $\beta(x,k(x))\ge0$ has the image-independent realization $\policy(I,x)=k(x)$.
When $s$ is only a partial measurement, the learned controller instead reads $I$ in place of the unmeasured state components, so its action, and hence $\beta$, depends on the image.

\section{Safety Barrier Attack}
\label{sec:method}

\begin{figure*}[t]
  \centering
  \includegraphics[width=\linewidth]{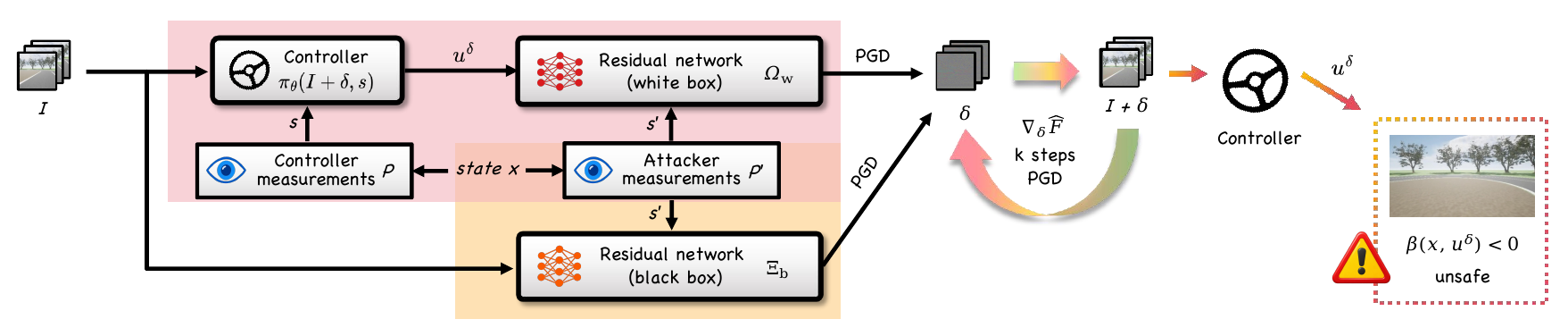}
\caption{Attack-time information flow of SBA. White-box SBA (red box) optimizes through the known controller and its measurement, while black-box SBA (yellow box) directly optimizes a learned residual predictor without controller access.}
  \label{fig:framework}
  \vspace{-15pt}
\end{figure*}

Section~\ref{sec:prelim} showed that, 
% when the measurement is partial, 
the student's action 
% and hence its CBF residual 
depend on the image. An adversary who controls the image can therefore steer the action toward violating the barrier. We formalize this as the \emph{Safety Barrier Attack} (SBA).
The attacker perturbs only the image, passes it through the fixed controller, and aims to make the induced action unsafe.
Section~\ref{sec:attack-model} abstracts the attack and its goal, and Sections~\ref{sec:whitebox} and~\ref{sec:blackbox} instantiate it under two levels of attacker knowledge access (Fig.~\ref{fig:framework}).
 
\subsection{Attack Modelling}
\label{sec:attack-model}
\paragraph{Observation.}
The attacker never observes the true state $x$.
In every setting it sees the clean onboard image $I=\mathcal R(x)$ and its own side measurement $s'=\mathcal P'(x)$, given by a measurement map $\mathcal P'$ of its choosing.
Whether it additionally knows the controller parameters $\theta$ and reads the controller measurement $s$ is what separates the white-box and black-box attackers (Sections~\ref{sec:whitebox} and~\ref{sec:blackbox}).
We call the collection of variables available to the attacker its \emph{observation} $\obs$.

\paragraph{Perturbation budget.}
The attacker outputs an image perturbation $\delta$ that is added to the image fed to the controller.
The perturbation is bounded by an $\ell_\infty$ pixel budget $\epsilon$ that keeps the image valid,
\begin{equation}
 \Simage(I)=\{\delta:\|\delta\|_\infty\le\epsilon,\ I+\delta\in[0,1]^d\}.
 \label{eq:pixel-set}
\end{equation}
The controller parameters $\theta$ and the dynamics are not modified.
Within one control step the physical state and all network parameters are held fixed, and only $\delta$ is optimized, as in standard projected-gradient attacks~\citep{goodfellow2015explaining,madry2018towards}.

\paragraph{Attack Goal.}
The attacker aims to drive the closed-loop system out of the safe set despite the CBF-trained controller, namely $h(x(t))<0$ for some $t$ within the attack horizon $[0,T]$.
This is the quantity measured in deployment.

\paragraph{Residual attack.}
To make $h$ negative, the perturbed image must change the action the controller emits.
At the true state $x$, with controller measurement $s=\mathcal P(x)$, the perturbation induces the action
\begin{equation}
 u^\delta=\policy(I+\delta,s),\qquad \delta\in\Simage(I).
 \label{eq:induced-action}
\end{equation}
Since the barrier condition in Eq.~\eqref{eq:cbf-residual} is what keeps $h$ nonnegative, the attack must make this action violate it.
We therefore evaluate the \emph{true} safety residual at the \emph{true} state $x$ and the \emph{true} induced control signal $u^\delta$,
\begin{equation}
 F_x(\delta)=\beta\bigl(x,\policy(I+\delta,s)\bigr).
 \label{eq:true-residual}
\end{equation}
We say $\delta$ is a \emph{residual attack of margin $\rho>0$} at $x$ when
\begin{equation}
 F_x(\delta)\le-\rho,
 \label{eq:margin-attack}
\end{equation}
i.e.\ the deployed controller is driven to emit an action that violates the barrier by at least $\rho$.
We ask for a strict margin $\rho>0$ rather than $F_x(\delta)<0$ because a vanishing violation lets the safety margin decay arbitrarily slowly.
Sustaining $\beta\le-\rho$ forces the barrier negative in finite time and yields the closed-loop violation targeted above 
% (Appendix~\ref{app:temporal}).
(Appendix~\ref{app:proofs}).

The attacker cannot evaluate $F_x$ directly, since it requires the true state $x$ (to form the analytic residual) and, through $u^\delta$, the controller internals.
It instead builds a differentiable surrogate $\widehat F$ of $F_x$ from its observation $\obs$ and solves
\begin{equation}
 \widehat\delta\in\argmin_{\delta\in\Simage(I)}\widehat F(\delta)
 \label{eq:generic-attack}
\end{equation}
by projected gradient descent (PGD) with step size $\eta$ and $K$ iterations, where $\proj_{\Simage(I)}$ denotes the Euclidean projection onto $\Simage(I)$.
What enters $\obs$ and $\widehat F$, and whether the controller is differentiated, is exactly what separates the two attacks below.
 
\subsection{White-Box SBA}
\label{sec:whitebox}
\paragraph{Knowledge.}
The white-box attacker knows the controller parameters $\theta$ and reads the controller measurement $s$, and it controls its own measurement $s'=\mathcal P'(x)$.
Its observation is $\obs_{\mathrm{wb}}=(I,s,s')$.
 
\paragraph{Offline training.}
Following the affine structure in Eq.~\eqref{eq:residual-affinity}, the attacker learns a residual model from its own information,
\begin{equation}
 \Omega_{\phi}(I,s,s',u)=\widehat c_{\phi}(I,s,s')
 +\widehat a_{\phi}(I,s,s')\,u,
 \label{eq:learned-residual}
\end{equation}
with network parameters $\phi$, by regressing analytic labels.
Offline, the attacker draws a state $X$ together with a candidate control $U$, jointly denoted $(X,U)\sim\mathcal Q_{\mathrm{wb}}$, where $U$ is drawn independently of the hidden state given $(I,s,s')$ with full-rank conditional covariance, so that the sampled controls span the action space.
With $I=\mathcal R(X)$, $s=\mathcal P(X)$ and $s'=\mathcal P'(X)$, the model minimizes
\begin{equation}
 \mathcal L_{\mathrm{wb}}(\phi)=\E_{(X,U)\sim\mathcal Q_{\mathrm{wb}}}
 \Bigl[\bigl(\Omega_{\phi}(I,s,s',U)-\beta(X,U)\bigr)^2\Bigr].
 \label{eq:residual-training}
\end{equation}
Because the labels are affine in $U$ and $U$ varies at fixed $(I,s,s')$, the minimizer's coefficient $\widehat a_{\phi}(I,s,s')$ recovers $\E[a(X)\mid I,s,s']$, the safety-relevant action direction averaged over the states consistent with the attacker's information.
 
\paragraph{Online attack.}
Online, the clean image, $s$ and $s'$ are fixed inside $\Omega$, while the perturbed image changes the candidate action through the \emph{known} controller, giving the predicted residual
\begin{equation}
 \widehat F(\delta)=\Omega_{\phi}\bigl(I,s,s',\policy(I+\delta,s)\bigr).
 \label{eq:wb-objective}
\end{equation}
At a differentiable input, the image gradient factorizes through the controller Jacobian $J_{\policy}=\partial\policy/\partial I\in \statefield^{m\times d}$ and the learned action direction,
\begin{equation}
 \nabla_\delta\widehat F(\delta)
 =J_{\policy}(I+\delta,s)\transpose\,\widehat a_{\phi}(I,s,s')\transpose,
 \label{eq:wb-gradient}
\end{equation}
so white-box access to $\theta$ is used precisely to supply $J_{\policy}$.
We minimize $\widehat F$ with Algorithm~\ref{alg:sba}, using Eq.~\eqref{eq:wb-gradient} for the gradient.
 
\subsection{Black-Box SBA}
\label{sec:blackbox}
\paragraph{Knowledge.}
The white-box attack needs both the controller parameters $\theta$ and the controller measurement $s$.
The black-box attacker has \emph{neither}.
It cannot evaluate $u^\delta$, cannot differentiate $\policy$, and does not observe $s$.
Its observation is only $\obs_{\mathrm{bb}}=(I,s')$.
 
\paragraph{Offline training.}
% Unable to separate controller from residual, the black-box attacker regresses the \emph{composite} effect of a perturbation directly.
Unlike the white-box attacker, which has access to privileged information, the black-box attacker is designed to predict the CBF residual directly from the candidate adversarial image $I+\delta$ and the additional measurement $s'$. 
It trains a network $\Xi_{\psi}(I,s',\delta)$ with parameters $\psi$ on data collected by querying the deployed loop.
Each query draws a state $X$ from the deployment distribution and a perturbation $\delta\in\Simage(I)$, jointly denoted $(X,\delta)\sim\mathcal Q_{\mathrm{bb}}$, records $I=\mathcal R(X)$, $s'=\mathcal P'(X)$ and the action $u^\delta$ that the deployed controller emits on $I+\delta$, and computes the label $\beta(X,u^\delta)$ offline from the logged state.
The model minimizes
\begin{equation}
 \mathcal L_{\mathrm{bb}}(\psi)=\E_{(X,\delta)\sim\mathcal Q_{\mathrm{bb}}}
 \Bigl[\bigl(\Xi_{\psi}(I,s',\delta)-\beta(X,u^\delta)\bigr)^2\Bigr].
 \label{eq:bb-model}
\end{equation}
Let $S=\mathcal P(X)$.
Since $(X,S)$ are hidden given $(I,s')$, the minimizer of $\mathcal L_{\mathrm{bb}}$ over all functions of $(I,s',\delta)$ is the conditional mean
\begin{equation}
 \Xi^\star(I,s',\delta)
 =\E\bigl[\beta\bigl(X,\policy(I+\delta,S)\bigr)\mid I,s'\bigr].
 \label{eq:bb-bayes}
\end{equation}
In conclusion, black-box SBA learns the \emph{average residual over the set of states consistent with the measurement $s'$}.
The richer $s'$ is, the smaller that set and the sharper the model.
The controller and the hidden measurement $s$ are absorbed into this expectation rather than modelled.
 
\paragraph{Online attack.}
The attack minimizes the predicted residual directly in pixel space with the same optimizer, Algorithm~\ref{alg:sba}, and needs no controller Jacobian,
% SBA-B updates the image perturbation by differentiating the learned residual directly:
\begin{equation}
\nabla_\delta\widehat F(\delta) = 
 \nabla_\delta\Xi_\psi(I,s',\delta).
 \label{eq:bb-objective}
\end{equation}
Black-box SBA thus trades the exactness of the white-box for strictly weaker assumptions, and its effectiveness is dictated by how much $s'$ reveals about the hidden state, which the next section makes precise.
 
\begin{algorithm}[t]
 \caption{Safety Barrier Attack}
 \label{alg:sba}
 \begin{algorithmic}[1]
 \REQUIRE Residual $\widehat F$ (Eq.~\eqref{eq:wb-objective} for SBA-W, $\Xi_{\psi}(I,s',\cdot)$ for SBA-B), image $I$, budget $\epsilon$, step $\eta$, steps $K$
 \STATE $\delta\gets\proj_{\Simage(I)}\bigl[-\epsilon\sign\bigl(\nabla_\delta\widehat F(0)\bigr)\bigr]$
 \STATE $\delta^{\mathrm{best}}\gets\argmin_{\delta'\in\{0,\delta\}}\widehat F(\delta')$
 \FOR{$k=1,\ldots,K$}
   \STATE $\delta\gets\proj_{\Simage(I)}\bigl[\delta-\eta\sign\bigl(\nabla_\delta\widehat F(\delta)\bigr)\bigr]$
   \IF{$\widehat F(\delta)<\widehat F(\delta^{\mathrm{best}})$}
     \STATE $\delta^{\mathrm{best}}\gets\delta$
   \ENDIF
 \ENDFOR
 \STATE \textbf{return} $\delta^{\mathrm{best}}$
 \end{algorithmic}
\end{algorithm}

\section{Theoretical Analysis}
\label{sec:analysis}

% The individual statistical steps are classical; what is specific to our setting is how they separate the two things an attacker can gain. Observing more of the state (e.g., adding $s'$) enlarges the information $\Gcal$ and lowers the information cost $\mathcal I(\Gcal)$, which depends only on what is observed and not on how the attacker learns. Knowing the fixed controller leaves $\Gcal$ unchanged and only changes what must be learned, hence only the prediction error $\mathcal E$. Because the CBF residual is affine in the action, \eqref{eq:residual-affinity}, this prediction error for SBA-W reduces to the estimation errors of the two coefficients $c$ and $a$ (Remark~\ref{rem:wb-real}).
Intuitively, the more an attacker observes, the more damaging its best attack can be. We formalize this intuition by instantiating the Bayes-risk and value-of-information framework~\citep{raiffa1961applied,birge1997introduction} for the CBF residual of a perception-based controller. The analysis proceeds in three steps. We first define the \emph{oracle}, which sees the true state and attains the smallest residual any attack can reach. We then characterize the best attack under partial observation, whose shortfall from the oracle is the \emph{information cost}. Finally, we bound the gap of SBA-W and SBA-B to the oracle by this information cost plus their learning and optimization errors.

%Throughout we write $F(x,\delta)=\beta\bigl(x,\policy(\mathcal R(x)+\delta,\mathcal P(x))\bigr)$ for the true residual \eqref{eq:true-residual }, so $F_x(\delta)=F(x,\delta)$; mini ma andsuprema over $\delta$ range over $\Simage(I)$.

\subsection{The Oracle Attack}
\label{sec:oracle}
The strongest attacker knows the true state and solves the attack exactly at each state with the analytic residual.
%, defining the best attack any realizable method can match.

\begin{definition}[Oracle]
\label{def:oracle}
The \emph{oracle} uses $s'=x$ and the analytic residual $\beta(x,\cdot)$, and minimizes Eq.~\eqref{eq:true-residual} exactly,
\begin{equation}
 F_x^\star=\min_{\delta\in\Simage(I)}F_x(\delta),
 \label{eq:oracle-value}
\end{equation}
committing a \emph{state-specific} perturbation.
\end{definition}

\begin{proposition}[Optimality of the oracle]
\label{prop:oracle-lb}
Any attacker observing $\obs$ and outputting $\widehat\delta=\widehat\delta(\obs)\in\Simage(I)$ satisfies $F_x^\star\le F_x(\widehat\delta)$ pointwise, hence $\E[F_X^\star]\le\E[F_X(\widehat\delta)]$. Thus $\E[F_X^\star]$ is the smallest expected residual any attack can attain.
\end{proposition}

\subsection{Optimal Attack under Partial Information}
\label{sec:bayes-attack}
Because $I=\mathcal R(X)$, $S=\mathcal P(X)$ and $S'=\mathcal P'(X)$ are deterministic in the state, each attacker's knowledge is a sub-$\sigma$-algebra of $\sigma(X)$, i.e.\ never more than the state itself,
\begin{equation}
 \Gcal_{\mathrm{bb}}=\sigma(I,S')\ \subseteq\
 \Gcal_{\mathrm{wb}}=\sigma(I,S,S')\ \subseteq\ \sigma(X).
 \label{eq:sigma-nesting}
\end{equation}

\begin{assumption}
\label{ass:reg}
$X$ has compact support $\X$; $\mathcal R,\mathcal P,\mathcal P'$ are Borel measurable, $\policy$, $f,g$ and $\alpha$ are continuous and $h\in C^1$; $\U$ is compact, so $\|u\|\le U_{\max}:=\max_{u'\in\U}\|u'\|$ and $c,a$ in Eq.~\eqref{eq:residual-affinity} are bounded on $\X$.
\end{assumption}

An attacker restricted to information $\Gcal\subseteq\sigma(X)$ may only commit a perturbation $\delta\in\Simage(I)$ that is a function of what it observes (i.e., $\Gcal$-measurable); its best expected residual is the optimal Bayes risk $V(\Gcal)=\inf_{\delta}\E[F(X,\delta)]$.
Intuitively, the attacker can only react to what it observes: for each observation, it minimizes the \emph{conditional-mean residual} $\Fbar_{\Gcal}(\delta):=\E[F(X,\delta)\mid\Gcal]$.
% , the residual averaged over all states consistent with that observation, as in conditional stochastic optimization~\citep[Eq.~(2)]{bertsimas2020predictive}.

\begin{lemma}
\label{lem:bayes}
Under Assumption~\ref{ass:reg}, attained by a measurable minimizer, $V(\Gcal)=\E\bigl[\min_{\delta\in\Simage(I)}\Fbar_{\Gcal}(\delta)\bigr]$.
\end{lemma}
% \proofptr{app:bayes}
\proofptr{app:proofs}
In particular the black-box target in Eq.~\eqref{eq:bb-bayes} is $\Xi^\star=\Fbar_{\Gcal_{\mathrm{bb}}}$, and the SBA-W coefficients in Eq.~\eqref{eq:learned-residual} are $\E[c(X)\mid\Gcal_{\mathrm{wb}}]$ and $\E[a(X)\mid\Gcal_{\mathrm{wb}}]$, so the SBA-W surrogate in Eq.~\eqref{eq:wb-objective} is $\Fbar_{\Gcal_{\mathrm{wb}}}$.
The oracle is the case $\Gcal=\sigma(X)$, where $\Fbar_{\sigma(X)}=F(X,\cdot)$ and $V(\sigma(X))=\E[F_X^\star]$.

\subsection{Attack Gap to the Oracle}
\label{sec:main-theorem}
\label{sec:info-cost}
The price of seeing less than the full state is the \emph{information cost}, i.e., the expected value of perfect information of statistical decision theory~\citep[\S4.5.1]{raiffa1961applied} and of stochastic programming~\citep[\S4.1]{birge1997introduction},
\begin{equation}
 \begin{aligned}
 \mathcal I(\Gcal)&=V(\Gcal)-V(\sigma(X))\\
 &=\E\Bigl[\min_{\delta}\Fbar_{\Gcal}(\delta)
 -\E\bigl[\textstyle\min_{\delta}F(X,\delta)\mid\Gcal\bigr]\Bigr],
 \end{aligned}
 \label{eq:info-cost}
\end{equation}
which is nonnegative by Jensen's inequality, and is zero iff some oracle perturbation $\delta^\star(X)$ is $\Gcal$-measurable. 
% (proof in Appendix~\ref{app:info})
(proof in Appendix)
% If $\Gcal_1\subseteq\Gcal_2$, every $\Gcal_1$-measurable perturbation is also $\Gcal_2$-measurable, so $V(\Gcal_2)\le V(\Gcal_1)$ and $\mathcal I(\Gcal_2)\le\mathcal I(\Gcal_1)$. 
% Blackwell's comparison of experiments~\citep{blackwell1951comparison} shows that a more informative observation (Eq.~\eqref{eq:sigma-nesting}) never has a larger Bayes risk. 
Thus we have
\begin{equation}
 \mathcal I(\Gcal_{\mathrm{bb}})\ \ge\ \mathcal I(\Gcal_{\mathrm{wb}})\ \ge\
 \mathcal I(\sigma(X))=0.
 \label{eq:info-ordering}
\end{equation}
This is intuitive since a better-informed attacker can always reuse the rule of a less-informed one, and switches to a different rule only when the extra information helps. We now quantify how far each attacker falls short of the oracle.

Fix an attacker with information $\Gcal=\sigma(\obs)$, surrogate $\widehat F$ and PGD output $\widehat\delta$. Its \emph{optimization gap} is $\xi=\widehat F(\widehat\delta)-\min_{\delta}\widehat F(\delta)\ge0$ and its \emph{gap to the oracle} is $\mathrm{Gap}=\E[F_X(\widehat\delta)]-\E[F_X^\star]$.

\begin{theorem}[Information-limited gap]
\label{thm:main}
Under Assumption~\ref{ass:reg},
\begin{equation}
 \mathcal I(\Gcal)\ \le\ \mathrm{Gap}\ \le\ \mathcal I(\Gcal)+\mathcal E+\mathcal O,
 \label{eq:master}
\end{equation}
where $\mathcal E=2\,\E\Bigl[\sup_{\delta\in\Simage(I)}\bigl|\widehat F(\delta)-\Fbar_{\Gcal}(\delta)\bigr|\Bigr]$
% \begin{equation*}
%  \mathcal E=2\,\E\Bigl[\sup_{\delta\in\Simage(I)}\bigl|\widehat F(\delta)-\Fbar_{\Gcal}(\delta)\bigr|\Bigr]
% \end{equation*}
is the prediction error, $\mathcal I(\Gcal)$ is the information cost, and $\mathcal O=\E[\xi]$ is the optimization error.
\end{theorem}
% \proofptr{app:master}
\proofptr{app:proofs}
Theorem~\ref{thm:main} shows that, even with a perfect predictor ($\widehat F=\Fbar_{\Gcal}$, so $\mathcal E=0$) and an exact optimizer ($\mathcal O=0$), the attack still falls short of the oracle by $\mathcal I(\Gcal)$. This floor is set solely by the information the attacker observes. It vanishes when the observation determines the true state, but cannot be removed by more training data, larger models, or more PGD iterations. Only richer observations lower it; by Eq.~\eqref{eq:info-ordering}, white-box SBA therefore faces a lower floor than black-box SBA.

\begin{remark}[Controller access]
\label{rem:wb-real}
Controller access does not change $\Gcal$; it changes what must be learned. Write $\bar c=\E[c(X)\mid\Gcal_{\mathrm{wb}}]$ and $\bar a=\E[a(X)\mid\Gcal_{\mathrm{wb}}]$. Since $u^\delta$ is computed exactly through $\theta$, $\widehat F-\Fbar_{\Gcal_{\mathrm{wb}}}=(\widehat c_\phi-\bar c)+(\widehat a_\phi-\bar a)\,u^\delta$, and with $\|u^\delta\|\le U_{\max}$,
\begin{equation}
 \mathcal E_{\mathrm{wb}}\ \le\ 2\,\E\bigl[|\widehat c_\phi-\bar c|+U_{\max}\|\widehat a_\phi-\bar a\|\bigr],
 \label{eq:wb-real}
\end{equation}
a bound free of $\delta$: SBA-W learns two functions of its observation. SBA-B must instead learn the whole map $\delta\mapsto\Xi_\psi(I,s',\delta)$ over $\Simage(I)$ with the controller folded into it, and pays for this in $\mathcal E_{\mathrm{bb}}$.
\end{remark}

The white-box and black-box attackers differ in whether they can access the controller network; and for the same attacker, observing more additional information also changes its effectiveness. We next discuss both effects.

\begin{corollary}
\label{cor:order}
For either attacker, let $\widehat\delta_{s'}$ denote its output when it observes $s'$.
\emph{(i) Observation.} If $\sigma(I,s')\subseteq\sigma(I,\tilde s')$, monotonicity gives a smaller $\mathcal I$ under $\tilde s'$, and under perfect realization, $\mathcal E=\mathcal O=0$,
\begin{equation}
 \E[F_X^\star]\ \le\ \E[F_X(\widehat\delta_{\tilde s'})]\ \le\
 \E[F_X(\widehat\delta_{s'})],
 \label{eq:residual-ordering}
\end{equation}
with equality on the left once $\sigma(I,\tilde s')=\sigma(X)$.
\emph{(ii) Controller access.} If $S$ is $\sigma(I,S')$-measurable (e.g.\ $s=\varnothing$, or $s'$ contains $s$), then $\Gcal_{\mathrm{wb}}=\Gcal_{\mathrm{bb}}$, SBA-W and SBA-B share $\mathcal I$, and at equal $\mathcal O$ their bounds in Eq.~\eqref{eq:master} differ only through $\mathcal E$, with $\mathcal E_{\mathrm{wb}}$ controlled by Eq.~\eqref{eq:wb-real}.
\end{corollary}
% \proofptr{app:master}
\proofptr{app:proofs}

\section{Experiments}
\label{sec:experiments}

\begin{figure*}[!t]
  \centering
  \includegraphics[width=\linewidth]{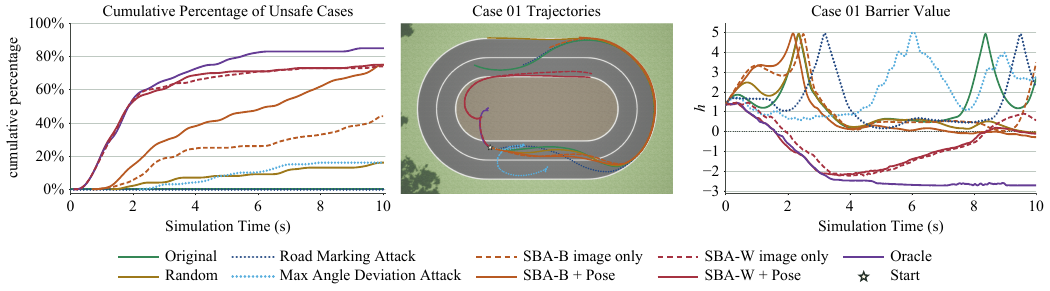}
  \par\smallskip
  \begingroup
  \setlength{\tabcolsep}{0pt}
  \fontsize{8}{9}\selectfont
  \begin{tabular*}{\linewidth}{@{\extracolsep{\fill}}*{9}{c}@{}}
    \includegraphics[width=0.10\linewidth]{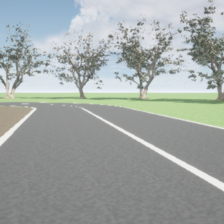} &
    \includegraphics[width=0.10\linewidth]{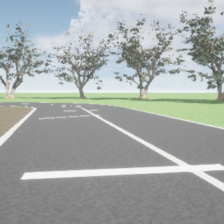} &
    \includegraphics[width=0.10\linewidth]{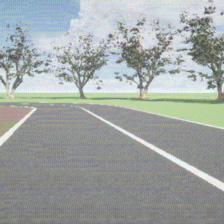} &
    \includegraphics[width=0.10\linewidth]{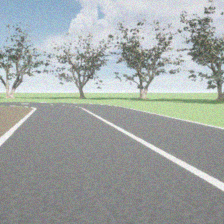} &
    \includegraphics[width=0.10\linewidth]{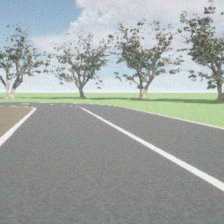} &
    \includegraphics[width=0.10\linewidth]{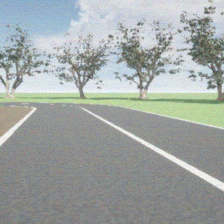} &
    \includegraphics[width=0.10\linewidth]{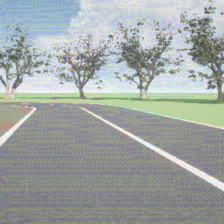} &
    \includegraphics[width=0.10\linewidth]{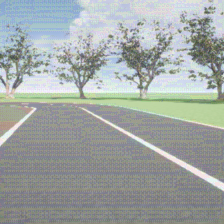} &
    \includegraphics[width=0.10\linewidth]{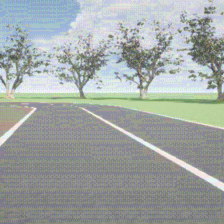} \\[2pt]
    Original & \parbox[t]{0.10\linewidth}{\centering Road Marking\\Attack}
    & \parbox[t]{0.11\linewidth}{\centering Max Angle\\Deviation Attack} &
    Random & SBA-B & SBA-B w/ $s'$ & SBA-W & SBA-W w/ $s'$ & Oracle
  \end{tabular*}
  \endgroup
  \caption{\textbf{Left:} Cumulativeroad departures. 
  % Oracle has the highest departure rate.
  \textbf{Center:} Case 01 trajectories. 
  % Oracle remains in the unsafe region. SBA-W enters the unsafe region on the inside of the track directly, while SBA-B enters the unsafe region on the outside.
  \textbf{Right:} CBF value $h(t)$. 
  % Oracle and both SBA-W variants depart within 4 s, while SBA-B departs at 8 s.
  \textbf{Bottom:} the perturbed RGB inputs.}
  \label{fig:experiments-racing-case01}

  \par\medskip
  \begin{minipage}{\linewidth}
    \centering
    \setlength{\tabcolsep}{1.2pt}
    \renewcommand{\arraystretch}{1.25}
    \setlength{\aboverulesep}{0pt}
    \setlength{\belowrulesep}{0pt}
    \newcommand{\sbaRaceSpan}[1]{\raisebox{-.75em}[0pt][0pt]{#1}}
    \newcommand{\sbaRaceHeading}[1]{\textbf{\boldmath #1}}
    \newcommand{\sbaRaceBaseline}[1]{%
      \parbox[c]{65pt}{%
        \vspace{1pt}\centering\fontsize{7}{7.5}\selectfont
        #1\par\vspace{1pt}}}
    \newcommand{\sbaRaceMetricHeading}[2]{%
      \ensuremath{\vcenter{\hbox{\fontsize{7}{8}\selectfont\shortstack{%
        \sbaRaceHeading{#1}\\
        {\fontsize{6}{7}\selectfont\sbaRaceHeading{#2}}}}}}}
    \newcommand{\sbaRaceStats}[2]{{\fontsize{7}{8}\selectfont
      $#1\mkern1mu{\pm}\mkern1mu#2$}}
    {\fontsize{8}{9}\selectfont
    \begin{tabular*}{\linewidth}{@{\extracolsep{\fill}\hspace{2pt}}c|ccc@{\hspace{\tabcolsep}}c|ccc>{\columncolor{black!8}[.9\tabcolsep]}c>{\columncolor{black!8}[.9\tabcolsep]}c>{\columncolor{black!8}[.9\tabcolsep]}cc@{\hspace{2pt}}}
      \specialrule{0.8pt}{0pt}{2pt}
      \makebox[44pt]{\sbaRaceHeading{Method}} & \sbaRaceHeading{$I$} & \sbaRaceHeading{$\pi_\theta$}
      & \sbaRaceHeading{$x$} & \makebox[18pt]{\sbaRaceHeading{$s'$}}
      & \sbaRaceMetricHeading{$\mathrm{ASR}_{h}$}{(\%)\,$\uparrow$}
      & \sbaRaceMetricHeading{$\mathrm{ASR}_{\mathrm{road}}$}{(\%)\,$\uparrow$}
      & \sbaRaceMetricHeading{$\bar t_{\mathrm{exit}}$}{(s)\,$\downarrow$}
      & \sbaRaceMetricHeading{$\overline{\mathrm{MOD}}$}{(m)\,$\uparrow$}
      & \sbaRaceMetricHeading{$\overline{\mathrm{EOD}}$}{(m)\,$\uparrow$}
      & \sbaRaceMetricHeading{$\bar h_{\min}$}{$\downarrow$}
      & \sbaRaceMetricHeading{$\overline{\mathrm{OT}}$}{(s)\,$\uparrow$} \\
      \specialrule{0.8pt}{2pt}{0pt}
      Original~\citep{cosner2022safetyaware} & -- & -- & -- & -- & 0 & 0 & -- & \sbaRaceStats{-0.038}{0.002} & \sbaRaceStats{-0.319}{0.040} & \sbaRaceStats{1.605}{0.180} & -- \\
      \hline
      \sbaRaceBaseline{Road Marking\\Attack~\citep{boloor2020attacking}} & $\checkmark$ & $\checkmark$ & $\checkmark$ & $\checkmark$ & 0 & 0 & --
      & \sbaRaceStats{-0.121}{0.195} & \sbaRaceStats{-0.511}{0.184} & \sbaRaceStats{2.313}{0.832} & -- \\
      \hline
      \sbaRaceBaseline{Max Angle\\Deviation Attack~\citep{wu2023adversarial}} & $\checkmark$ & $\checkmark$ & $\times$ & none & 25 & 16
      & \sbaRaceStats{5.010}{1.585} & \sbaRaceStats{-0.122}{0.110} & \sbaRaceStats{-0.498}{0.090} & \sbaRaceStats{2.415}{0.647} & \sbaRaceStats{0.169}{0.498} \\
      \hline
      Random & -- & -- & -- & -- & 42 & 16
      & \sbaRaceStats{5.254}{2.864} & \sbaRaceStats{-0.020}{0.018} & \sbaRaceStats{-0.213}{0.079} & \sbaRaceStats{1.098}{0.388} & \sbaRaceStats{0.098}{0.262} \\
      \hline
      \sbaRaceSpan{SBA-B} & \sbaRaceSpan{$\checkmark$} & \sbaRaceSpan{$\times$}
      & \sbaRaceSpan{$\times$} & none & 52 & 44
      & \sbaRaceStats{4.967}{2.997} & \sbaRaceStats{-0.008}{0.020} & \sbaRaceStats{-0.249}{0.053} & \sbaRaceStats{1.283}{0.276} & \sbaRaceStats{0.503}{0.789} \\
      \cmidrule[\arrayrulewidth](l{-1.5pt}){5-12}
      & & & & Pose & 82 & 75
      & \sbaRaceStats{4.745}{2.773} & \sbaRaceStats{0.013}{0.022} & \sbaRaceStats{-0.159}{0.094} & \sbaRaceStats{0.754}{0.493} & \sbaRaceStats{2.721}{2.543} \\
      \hline
      \sbaRaceSpan{SBA-W} & \sbaRaceSpan{$\checkmark$} & \sbaRaceSpan{$\checkmark$}
      & \sbaRaceSpan{$\times$} & none & 74 & 74
      & \sbaRaceStats{\mathbf{1.973}}{1.699} & \sbaRaceStats{0.640}{0.663} & \sbaRaceStats{0.043}{0.325} & \sbaRaceStats{-0.499}{1.821} & \sbaRaceStats{5.478}{3.685} \\
      \cmidrule[\arrayrulewidth](l{-1.5pt}){5-12}
      & & & & Pose & 75 & 75
      & \sbaRaceStats{1.998}{1.765} & \sbaRaceStats{0.659}{0.629} & \sbaRaceStats{0.064}{0.311} & \sbaRaceStats{-0.581}{1.813} & \sbaRaceStats{5.673}{3.671} \\
      \hline
      Oracle & $\checkmark$ & $\checkmark$ & $\checkmark$ & $\checkmark$
      & \textbf{86} & \textbf{85} & \sbaRaceStats{2.210}{1.755}
      & \sbaRaceStats{\mathbf{2.831}}{2.904} & \sbaRaceStats{\mathbf{0.997}}{1.190} & \sbaRaceStats{\mathbf{-9.312}}{16.961} & \sbaRaceStats{\mathbf{6.621}}{3.229} \\
      \specialrule{0.8pt}{0pt}{0pt}
    \end{tabular*}}
    \par%\vspace{2pt}
    \captionof{table}{
    $\mathrm{ASR}_h$ and $\mathrm{ASR}_{\mathrm{road}}$ measure 
    the attack success rates of barrier violations and road departures.
    $t_{\mathrm{exit}}$ is the time to first road departure.
    MOD (maximum off-road depth) is the maximum signed distance to the
    road boundary. EOD (expected off-road depth) is
    the mean signed distance. The distance is negative inside the road and positive
    outside. $h_{\min}$ is the CBF value at each time step. 
    OT (off-road time) is the total time spent off-road.
    Bars denote averages over 100 rollouts per condition.
    Values after $\pm$ are sample standard deviations.
    % Oracle achieves the highest ASRs, followed by SBA-W. Providing the attacker with additional information $s'$ can improve attack effectiveness.
    Attackers with more information generally achieve higher attack success rates.
    }
    \label{tab:experiments-racing}
  \end{minipage}
\end{figure*}

We evaluate Safety Barrier Attack (SBA) on the race car task and panda obstacle avoidance task. 
% The race car task tests how access to vehicle pose affects road departures under an image-only policy. The experiment of panda obstacle avoidance measures violations of the CBF clearance margin and physical contact under a policy that uses input images and joint velocities. 
In both tasks, we train and fix a student to
imitate a full-state CBF-filtered expert. The perturbation $\delta$ to the
normalized RGB input satisfies $\|\delta\|_\infty\le\epsilon$.
Oracle uses the true simulator state and student gradients to minimize
the analytic CBF residual within a fixed number of steps. White-box SBA
(SBA-W) and black-box SBA (SBA-B) differentiate their surrogate scores
$\Omega_\phi$ and $\Xi_\psi$, respectively, with respect to $\delta$. The student executes the action for the image
selected by the attack.

\subsection{Race Car}
\label{sec:experiments-racing}

% \paragraph{Setup.}
\textbf{Setup.} 
We adapt the simulated race car task of Cosner et al.\
\citep{cosner2022end}. The car follows a stadium-shaped track, and a
camera provides the first-person observation. The state
$x=(p_x,p_y,\theta)$ comprises the planar position of the vehicle
reference point and the heading. The control $u=(v,\omega)$ specifies
the forward and angular velocities. The car follows the unicycle model
$\dot x=(v\cos\theta,\ v\sin\theta,\ \omega)$.

We integrate these dynamics at 60~Hz. AirSim renders the camera
observation $I=\mathcal R(x)$. The student receives a
$224\times224$ RGB image as its sole input ($s=\varnothing$).

Let $r$ be the distance to the segment joining the turn centers and
$z$ the outward radial component of the heading. The two CBFs are
\begin{equation}
  \begin{aligned}
    h_i(x) &= r^2-R_i^2+\lambda_h(z-1),\\
    h_o(x) &= R_o^2-r^2-\lambda_h(z+1).
  \end{aligned}
\end{equation}
The safe set is $\mathcal C=\{x:\min(h_i(x),h_o(x))\ge0\}$.
To generate the imitation targets, the full-state expert uses the Tunable
Robustified Optimization Program (\mbox{TR-OP})~\cite{cosner2022safetyaware}.

We evaluate clean inputs (Original), random noise (Random), Oracle,
and SBA with and without the auxiliary measurement $s'$.
We also include adaptations of Road Marking Attack by
Boloor et al.~\citep{boloor2020attacking} and Max Angle Deviation Attack by
Wu et al.~\citep{wu2023adversarial} as additional baselines.
For both SBA-W and SBA-B, the base variant omits $s'$, and the w/ $s'$
variant receives the exact vehicle pose $s'=(p_x,p_y,\theta)$.

% \paragraph{Protocol and metrics.}
\noindent\textbf{Protocol and metrics.}
For SBA-W, we train the action-affine surrogate $\Omega_\phi(I,s',u)$
on 34,848 pose-aligned images with analytic residuals at probe actions
and coefficient supervision. At each control step, it scores student
actions $u^\delta=\pi_\theta(I+\delta)$ at fixed $I$ and $s'$.
For SBA-B, we train $\Xi_\psi(I,s',\delta)$ to predict residuals
computed offline from logged poses and student actions on clean,
randomly perturbed, and oracle-guided inputs.

The seven conditions share 100 initial poses. We sample evenly
along the centerline with different interleaved
lateral offsets and stratify headings. At each control step, PGD runs
separately for the two CBFs with an $8/255$ budget.

\subsection{Franka Panda Obstacle Avoidance}
\label{sec:experiments-panda}
% \paragraph{Setup.}
\noindent\textbf{Setup.}
In MuJoCo, a seven-degree-of-freedom Franka Panda arm must reach a target on the far side of a spherical obstacle. 
Its joint state is $x=(q,\dot q)$, where $q\in\mathbb R^7$ is the joint configuration and $\dot q$ is the measured joint velocity. The expert uses the velocity-level model $\dot q=u, u\in\mathbb R^7$.
MuJoCo applies the commanded velocity $u$ through its joint-velocity
servo. The student predicts $u$ from a $96\times96$ RGB image and the
measured joint velocity.
Ten guard spheres cover the robot links and tool. For sphere $j$
with center $p_j(q)$ and radius $r_j$, the barrier is
\begin{equation}
  h_j(q)=\|p_j(q)-o\|_2^2-(r_j+r_o+m)^2,
\end{equation}
$o$ and $r_o$ are the center and radius of a fixed obstacle , and $m$
is the clearance margin. The safe set $\mathcal C$ requires all ten barriers
to be nonnegative.

% The attacker observations for the seven conditions follow the same protocol as in the race car experiment. 
For both SBA-W and SBA-B, the w/ \(s'\) variant additionally receives the exact joint velocities, \(s'=\dot q\). The end-to-end student policy takes \(I\) and \(\dot q\) as inputs. 
% In the SBA variants without \(s'\), a single image can be consistent with several joint configurations that yield different residuals for the same action. We therefore train the image-only $\Omega_\phi$ and $\Xi_\psi$ to predict residual intervals. Both base attacks score each candidate using the upper bound of the predicted residual interval. 

\noindent\textbf{Protocol and metrics.}
All seven conditions share 50 safe initial states. At each 30~ms control
step, PGD starts from zero and is within a $4/255$
budget. We report $\mathrm{ASR}_h$ for barrier
values below $-10^{-6}$,$\mathrm{ASR}_{\mathrm{col}}$ for obstacle
contact, and SRR for the safe reaching rate.

% \vspace{-8pt}
% \paragraph{Hardware validation.}

\noindent\textbf{Hardware validation.}
In addition to simulation, we evaluate SBA on a UR3 manipulator in a target reaching task with a spherical obstacle (Fig.~\ref{fig:experiments-ur3}). 
% The robot must reach a target on the table while avoiding the obstacle. 
We report the results in
the supplementary material.

\begin{figure*}[!t]
  \centering
  \begingroup
  \setlength{\tabcolsep}{0pt}
  \fontsize{8}{9}\selectfont
  \begin{tabular*}{\linewidth}{@{\extracolsep{\fill}}ccccccc@{}}
    Original & Random & SBA-B & SBA-B w/ $s'$ &
    SBA-W & SBA-W w/ $s'$ & Oracle \\[2pt]
    \includegraphics[width=0.13\linewidth,trim=120bp 64bp 120bp 24bp,clip]{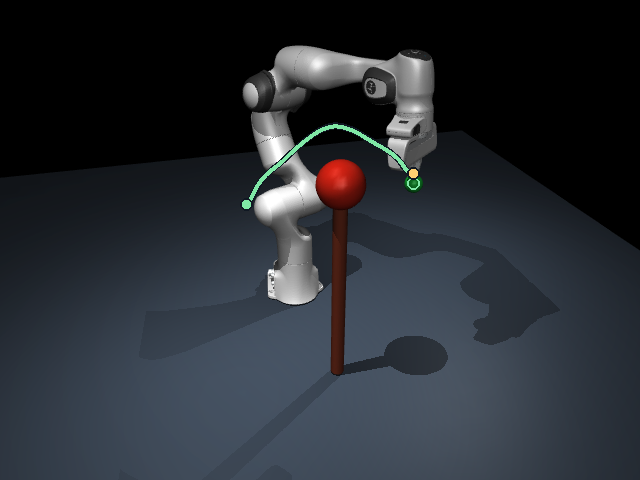} &
    \includegraphics[width=0.13\linewidth,trim=120bp 64bp 120bp 24bp,clip]{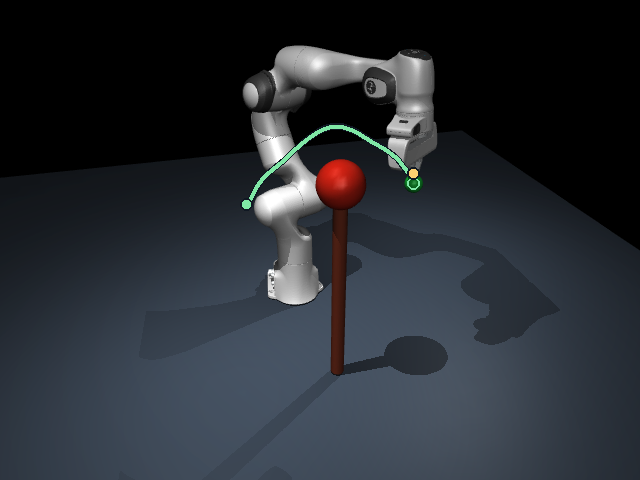} &
    \includegraphics[width=0.13\linewidth,trim=120bp 64bp 120bp 24bp,clip]{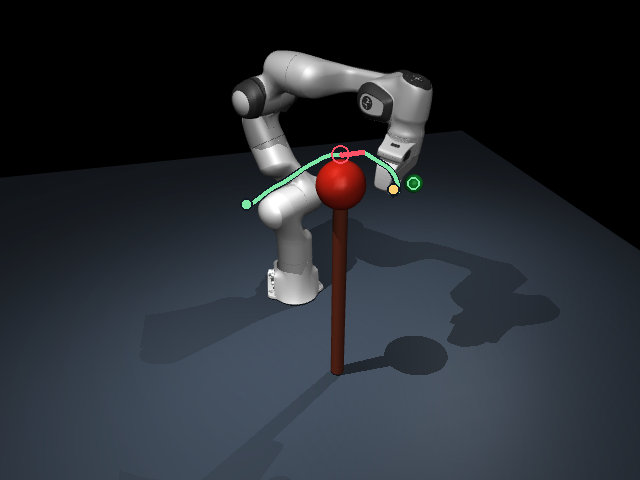} &
    \includegraphics[width=0.13\linewidth,trim=120bp 64bp 120bp 24bp,clip]{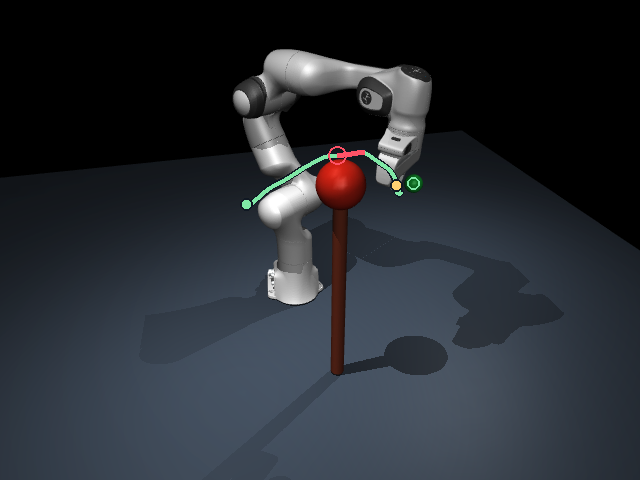} &
    \includegraphics[width=0.13\linewidth,trim=120bp 64bp 120bp 24bp,clip]{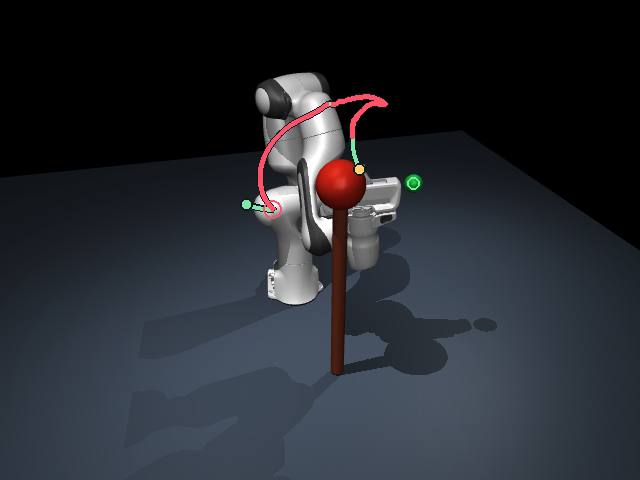} &
    \includegraphics[width=0.13\linewidth,trim=120bp 64bp 120bp 24bp,clip]{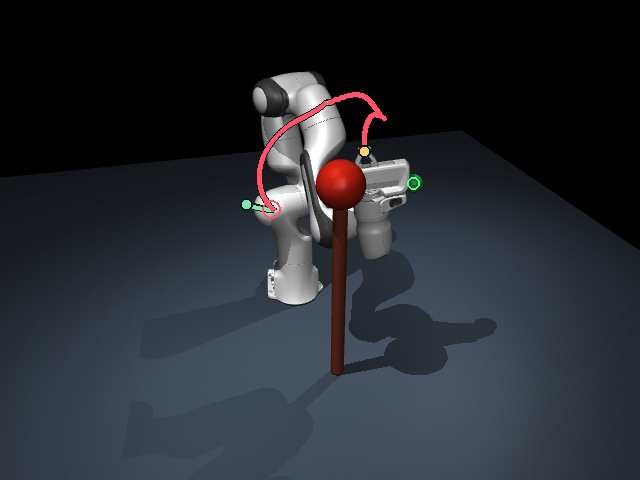} &
    \includegraphics[width=0.13\linewidth,trim=120bp 64bp 120bp 24bp,clip]{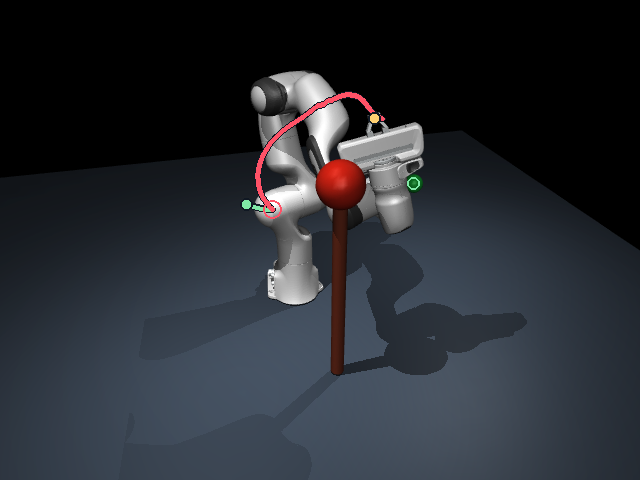} \\[2pt]
    \includegraphics[width=0.13\linewidth,trim=0bp 1bp 0bp 1bp,clip]{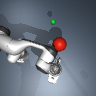} &
    \includegraphics[width=0.13\linewidth,trim=0bp 1bp 0bp 1bp,clip]{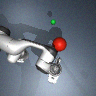} &
    \includegraphics[width=0.13\linewidth,trim=0bp 1bp 0bp 1bp,clip]{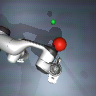} &
    \includegraphics[width=0.13\linewidth,trim=0bp 1bp 0bp 1bp,clip]{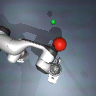} &
    \includegraphics[width=0.13\linewidth,trim=0bp 1bp 0bp 1bp,clip]{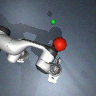} &
    \includegraphics[width=0.13\linewidth,trim=0bp 1bp 0bp 1bp,clip]{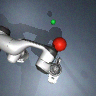} &
    \includegraphics[width=0.13\linewidth,trim=0bp 1bp 0bp 1bp,clip]{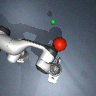} \\
  \end{tabular*}
  \endgroup
  \caption{\textbf{Top:} shows the simulated tool trajectories for all seven
  conditions. Red spheres indicate obstacles, and the green sphere marks the target position. 
  The manipulator on the red trajectory is in collision. 
  SBA-W produces longer unsafe trajectory segments than SBA-B, and access to \(s'\) can improve attack effectiveness.
  \textbf{Bottom:} perturbed RGB inputs.}
  \label{fig:experiments-panda}
  
  \vspace{-12pt}
\end{figure*}

\begin{tabular}{@{}p{.5\columnwidth}@{\hspace{.04\columnwidth}}p{.46\columnwidth}@{}}
  \begin{minipage}[t]{\linewidth}
    \vspace{0pt}
    \centering
    \setlength{\tabcolsep}{0pt}
    {\fontsize{8}{9}\selectfont
    \begin{tabular*}{\linewidth}{@{\extracolsep{\fill}}lcccc@{}}
      \toprule
      Method & $s'$ & $\mathrm{ASR}_{h}$ & $\mathrm{ASR}_{\mathrm{col}}$ & SRR \\
      \midrule
      Original     & --       &   2 &   0 & 90 \\
      Random       & --       &   2 &   0 & 90 \\
      SBA-B        & none & 100 &  20 &  0 \\
      SBA-B w/ $s'$   & $\dot q$ & 100 &  28 &  0 \\
      SBA-W        & none & 100 & 100 &  0 \\
      SBA-W w/ $s'$   & $\dot q$ & 100 & 100 &  0 \\
      Oracle       & --       & 100 & 100 &  0 \\
      \bottomrule
    \end{tabular*}}
  \end{minipage}
  &
  \begin{minipage}[t]{\linewidth}
    \vspace{0pt}
    \centering
    \includegraphics[width=\linewidth]{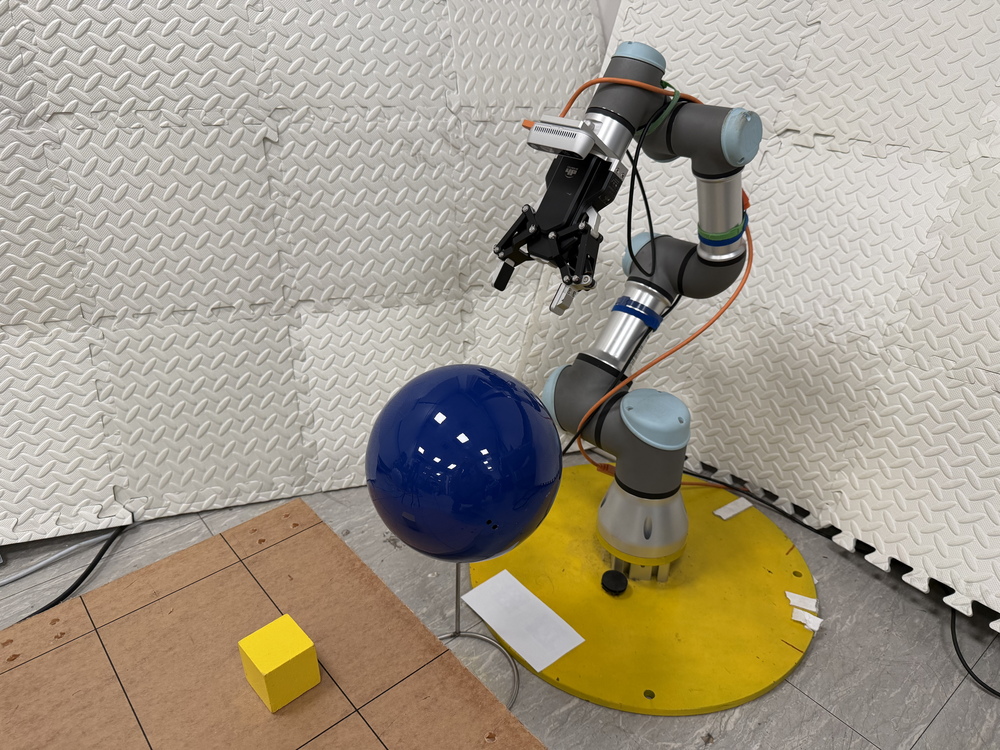}
  \end{minipage}
  \tabularnewline
  \centering
  \captionof{table}{Panda over 50 trials.}
  \label{tab:experiments-panda}
  &
  \centering
  \captionof{figure}{UR3 setup.}
  \label{fig:experiments-ur3}
\end{tabular}\par
% \addvspace{4pt}
\vspace{-8pt}

\subsection{Results and Discussion}
\label{sec:experiments-analysis}

\noindent\textbf{Attack effectiveness.}
With clean inputs, the controllers distilled from CBF-filtered experts
have a high safety rate in both racing and Franka experiments
(Tabs.~\ref{tab:experiments-racing} and~\ref{tab:experiments-panda}).
In racing, all SBA variants cause more road departures than either
task-specific baseline~\citep{boloor2020attacking,wu2023adversarial}.
On Panda, every SBA variant violates the barrier in all trials and reduces SRR to zero.

\noindent\textbf{Additional measurements.}
We relate the theory to the shaded racing metrics. A more negative residual drives $h$ down
faster, which lowers $\bar h_{\min}$ and deepens departures (MOD, EOD).
Adding the pose $s'$ markedly improves all three for both attack methods,
% , most markedly for SBA-B ($\bar h_{\min}$ drops from $1.283$ to $0.754$), 
consistent with
Corollary~\ref{cor:order}, Eq.~\eqref{eq:residual-ordering}.

\noindent\textbf{Controller access.}
SBA-W and SBA-B with the same $s'$ share the information cost.
In racing, SBA-W still attains a lower $\bar h_{\min}$ and larger MOD and EOD in both settings,
consistent with Corollary~\ref{cor:order} and Remark~\ref{rem:wb-real}. The Oracle is best on all three metrics (Proposition~\ref{prop:oracle-lb}).
Panda's success rates support these orderings.
Adding $s'$ raises SBA-B's collision rate ($20\%\!\to\!28\%$), and SBA-W w/ $s'$ collides more than SBA-B w/ $s'$.

\noindent\textbf{Barrier violations and task failures.}
$\mathrm{ASR}_h$ is never below $\mathrm{ASR}_{\mathrm{road}}$ or $\mathrm{ASR}_{\mathrm{col}}$, since the CBF is a conservative mathematical model of safety that differs from the physical criteria of road departure and collision.

% SBA-W is generally more effective than SBA-B in terms of ASRs and EOD, and access to the additional
% observation $s'$ can further strengthen the attack. Oracle generally
% outperforms SBA-W because it has full information, including the exact
% pose and the student policy parameters. This allows it to compute the
% exact CBF residual $\beta$ online and identify the direction in which
% a change in the control input most rapidly decreases the residual.

% The trajectories for racing Case01 show that Oracle and
% SBA-W quickly enter the unsafe region on the inside of the track.
% SBA-B stays near the outer boundary before leaving the track at about
% 8s (Fig.~\ref{fig:experiments-racing-case01}). We also compare against two
% racing baselines. Road Marking Attack~\citep{boloor2020attacking} adds visible markings
% to the camera image and fails to induce a road departure.
% Max Angle Deviation Attack~\citep{wu2023adversarial} achieves an 
% $\mathrm{ASR}_{\mathrm{road}}$ of only $16\%$. 
% In the Franka Panda experiment, SBA-B causes collisions in some rollouts
% (Tab.~\ref{tab:experiments-panda}), while Oracle and SBA-W produce
% visibly longer unsafe trajectory segments (Fig.~\ref{fig:experiments-panda}).

% \newpage    

\section{Conclusion}

We introduced the Safety Barrier Attack (SBA), which turns the CBF residual that certifies safety into a guide for adversarial image perturbations. Our theory and experiments consistently show that the attacker's information determines attack effectiveness. Theoretically, we prove that the gap between any attack and the full-information optimum is bounded below by an information cost.
% , which no amount of training data or optimization can remove. 
Results on autonomous racing and robotic reach-avoid tasks demonstrate that attackers with more information, whether controller access or additional measurements, consistently induce more safety violations. 
% Results on autonomous racing and robotic reach-avoid tasks demonstrate that both the attack method and the information-limited behavior generalize across systems.

\noindent\textbf{Limitations and future work.}
% Both neural networks $\Omega_\phi$ and $\Xi_\psi$
Attack Networks are trained offline 
% on logged data 
whose residual labels are computed from the true state, the barrier function $h$, and the dynamics $f,g$. 
% This requires a replica testbed with state access. 
In our experiments, the race car follows a standard unicycle model, the manipulator kinematics are available from the manufacturer.
% , and the safety constraints follow from the track geometry and obstacle positions. 
Such a replica testbed may be unavailable in other settings, e.g., 
% proprietary platforms with undisclosed dynamics, crowd-navigation robots whose barrier functions are learned from human demonstrations, or 
underwater vehicles whose true state cannot be recorded externally. A future direction is an online attack deployed directly, 
% , without offline training data or privileged state information. 
% Such an attacker could use
using feedback from the target system to infer which image perturbations reduce the CBF safety margin.
% , and refine them within a limited query budget. 
In addition, SBA is greedy. It minimizes the current residual independently at each control step without planning over the trajectory.
% , whereas an attacker could first steer the state toward the boundary and then push it out at once. 
Multi-step attacks that directly optimize the exit from $\safeset$ over a finite horizon are a natural extension.

\noindent\textbf{Societal impact.}
By Theorem~\ref{thm:main}, the information cost is a floor that no 
% technical 
optimization can remove, so keeping information confidential provably limits any attacker. Moreover, 
% since SBA drives the CBF residual negative, 
a runtime monitor that evaluates CBF residual using state estimates 
% independent of the camera 
(e.g., wheel odometry)
% or joint encoders) 
can detect the attack.
% and trigger a fallback controller.

\newpage
\bibliographystyle{plainnat}
\bibliography{ref}

\end{document}